\documentclass[11pt]{article}
\usepackage[margin=1in]{geometry}
\usepackage[T1]{fontenc}
\usepackage{lmodern}
\usepackage{microtype}
\usepackage{graphicx}
\usepackage{booktabs}
\usepackage{amsmath,amssymb,amsthm}
\usepackage[table]{xcolor}
\usepackage[round]{natbib}
\usepackage{caption}
\usepackage[colorlinks=true,linkcolor=blue!50!black,citecolor=blue!50!black,urlcolor=blue!50!black]{hyperref}
\definecolor{hdrgray}{HTML}{ECEEF1}
\definecolor{ourhl}{HTML}{E6F2E8}

\newtheorem{proposition}{Proposition}
\newtheorem{lemma}{Lemma}

\title{Trading Loops for Layers:\\ Distilling Recurrent-Depth Transformers into Feed-Forward Students}
\author{James O' Neill\thanks{Corresponding author, \texttt{james.oneill@intercom.com}.} \qquad Fergal Reid\\[4pt]
Fin AI Research}
\date{}

\begin{document}
\maketitle

\begin{abstract}
Recurrent-depth transformers such as Ouro and Huginn apply a shared block of layers several times. This buys
depth without adding parameters, and it charges a full pass through the block for every loop at inference. We
study the opposite trade. We unroll $t$ loops of a pretrained looped model into $t$ untied copies of its block,
an ordinary feed-forward transformer with the layer evaluations of the teacher at $t$ loops, and train it
towards the teacher's full-loop behaviour with a rank-32 adapter per block, fitted on gold-labelled
multiple-choice data and merged into the weights at a scale of $0.7$. Where the copy does not reproduce the
teacher, as for Ouro beyond one loop, the student is first distilled on a few billion tokens. We show that
when the teacher's per-loop updates shrink at rate $\rho$, its output at $t$ loops is within $O(\rho^{2t})$
nats per token of its output at any larger loop count, so the depth a student needs does not grow with the
number of loops it replaces. For Huginn we measure $\rho\approx0.85$. On a ten-task suite, Ouro-1.4B
students with 24 and 48 layers exceed the teacher at the same number of layer evaluations by $11.1$ and
$3.3$ points, and the 72-layer student matches the teacher at three and four loops. On six multiple-choice
tasks, Huginn-3.5B students exceed the teacher at the same recurrence count by $6.7$ to $10.5$ points.
Trained without labels on the 32-step teacher's outputs alone, a 12-step student matches the teacher at 32
steps. A looped control with one shared adapter of the same size matches the students at 4 and 8 steps and
falls $2.9$ points behind at 12. The price is weight memory, $t$ copies of the block for Ouro and under
$5\%$ more parameters for Huginn. The gains are largest on multiple-choice tasks, and on generative
reasoning the 72-layer student trails the three-loop teacher by $3.5$ points.
\end{abstract}

\section{Introduction}
\label{sec:intro}
Recurrent-depth, or looped, transformers reuse one block of layers several times within a forward pass. The
idea goes back to Universal Transformers \citep{dehghani2019universal} and has recently been scaled to
multi-billion-parameter language models: Ouro \citep{zhu2025ouro} loops its whole 24-layer stack four times,
and Huginn \citep{geiping2025scaling} loops a four-layer core between a fixed prelude and coda for up to 32
steps. Looping trades compute for parameters. A block of $L_r$ layers run for $T$ loops performs $T L_r$ layer
evaluations per token while storing $L_r$ layers of weights, and the loop count becomes a test-time knob for
how much computation to spend.

That trade is the right one when weight memory is the binding constraint. In many serving settings it is not.
Throughput and cost per token are set by the number of layer evaluations, and a model that needs four passes
through its block to reach its best quality pays for all four on every token. A looped model run at fewer loops
than it was trained for is cheaper, but its early-loop outputs are a by-product of training for the full loop
count and are much weaker. Ouro-1.4B scores $0.647$ on our ten-task suite at four loops and $0.406$ at one.

This paper studies the reverse trade for a pretrained looped model. We spend parameters to recover quality at a
fixed number of layer evaluations. We \emph{unroll} $t$ loops into $t$ untied copies of the block, which gives a
standard feed-forward transformer that evaluates as many layers per token as the teacher does at $t$ loops, and
we then train the copies towards what the teacher computes with all of its loops. The looped model uses the
same weights for its first pass and its last. The unrolled groups are separate parameters, so training can
change each one on its own.

\begin{figure}[t]
\centering
\includegraphics[width=\linewidth]{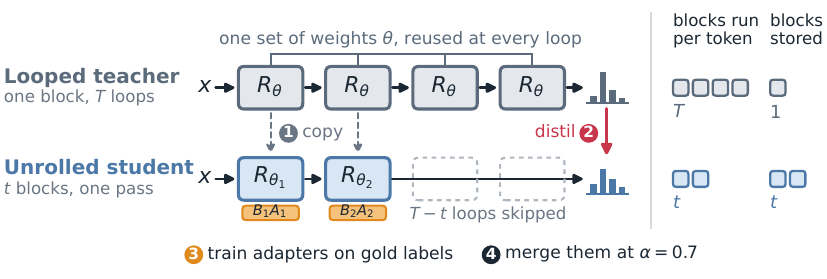}
\caption{\textbf{From loops to layers}, drawn for $T=4$ and $t=2$. The looped teacher runs one block
$R_\theta$ at every loop. The student has $t<T$ blocks with separate parameters, each initialised as a copy of
the teacher's block (1). It runs $t$ blocks per token where the full-loop teacher runs $T$, and stores $t$
blocks where the teacher stores one. Where the copy does not reproduce the teacher, all student weights are
trained towards the teacher's output at its full loop count (2). A rank-32 adapter $B_sA_s$ per block is
then trained on gold-labelled multiple-choice data with the blocks frozen (3), and its update is added to
the weights at scale $\alpha=0.7$ (4).}
\label{fig:concept}
\end{figure}

The pipeline has up to four steps (Fig.~\ref{fig:concept}). \emph{Unroll} copies the block. \emph{Distil}
trains the whole student against the full-loop teacher, and is needed only when the copy does not already
reproduce the teacher. \emph{Align} freezes the student and trains a low-rank adapter \citep{hu2022lora} per
unrolled group on gold-labelled multiple-choice data. \emph{Fuse} adds the adapter update to the weights at a
reduced scale, which keeps most of the multiple-choice gain and removes the cost that alignment imposes on
generative tasks. For Huginn the unroll is exact, so the pipeline is unroll, align, fuse, and the result can be
stored as the original shared block plus per-step adapters. For Ouro the copy is exact only at one loop, because
the model normalises its state between loops, so the students are distilled first.

We report the following.
\begin{itemize}\itemsep2pt
\item \textbf{Ouro.} At 24 and 48 layers the students exceed Ouro-1.4B at the same number of layer evaluations
by $11.1$ and $3.3$ points on a ten-task mean. At 72 layers the student scores $0.649$, against $0.638$ for
the teacher at three loops and $0.647$ at its full four loops (Table~\ref{tab:frontier}). The distillation
step accounts for most of the gain at 24 layers, and the align and fuse steps add $1.7$ to $4.1$ points at
every depth.
\item \textbf{Huginn.} With an exact unroll and no distillation step, adapters and fusion alone lift the
six-task multiple-choice mean by $10.5$, $8.0$ and $6.7$ points over the teacher at 4, 8 and 12 recurrence
steps. The 8- and 12-step students score above the best value the teacher reaches at any step count
(Table~\ref{tab:huginn}). With the labels removed and the 32-step teacher's output distribution as the only
target, a 4-step student reaches the teacher's accuracy at 8 steps and a 12-step student its accuracy at 32
(Table~\ref{tab:huginn-signal}). A looped control with one shared adapter of the same size matches the
per-step students at 4 and 8 steps and is $2.9$ points behind at 12 (Table~\ref{tab:huginn-tied}), so
separate parameters per step matter at the deepest setting and the shallow gains are available with the
weights still shared.
\item \textbf{Controls.} Adapters trained on the looped Ouro teacher with the same alignment data bring its
multiple-choice accuracy close to the students' and lower its generative accuracy. On the ten-task mean the
students stay $6.7$ to $8.2$ points ahead of it at matched layer evaluations (Fig.~\ref{fig:control}).
Training on the alignment data from random initialisation reaches $0.245$, so the alignment data alone does
not account for the students' scores.
\item \textbf{How much can be removed.} If the teacher's per-loop steps shrink at rate $\rho<1$, the teacher
at $t$ loops is within a divergence of order $\rho^{2t}$ of the teacher at any larger loop count, so the
number of blocks needed for a given accuracy does not grow with the number of loops being replaced
(Proposition~\ref{prop:trunc}). In a linear model of the loop, a rank-$k$ change to one unrolled block
improves the rate from the slowest mode to the $(k{+}1)$-th. Huginn's recurrence contracts at about $0.85$
per step, and its output at 12 steps is $0.034$ nats per token from its output at 32
(Fig.~\ref{fig:contraction}).
\item \textbf{Where the gains are.} Alignment raises the six multiple-choice tasks by $3$ to $7$ points and
lowers the three generative tasks by $2.5$ to $5.6$. Fusion at scale $0.7$ keeps the first and removes the
second (Fig.~\ref{fig:analysis}a). On generative tasks alone the students lead the teacher at 24 and 48 layers
and trail it by $3.5$ points at 72 (Fig.~\ref{fig:analysis}b).
\end{itemize}

\section{Related Work}
\label{sec:related}
\paragraph{Looped and recurrent-depth transformers.}
Weight sharing across depth appears in Universal Transformers \citep{dehghani2019universal}, ALBERT
\citep{lan2019albert} and deep equilibrium models \citep{bai2019deep}. Looped transformers have been studied as
programmable computers \citep{giannou2023looped}, as learners of iterative algorithms
\citep{yang2024looped} and for length generalisation \citep{fan2025looped}, and mixture-of-experts variants
have narrowed the gap to standard models on language modelling \citep{csordas2024moeut}. Ouro
\citep{zhu2025ouro} and Huginn \citep{geiping2025scaling} train looped language models at the scale of
billions of parameters and use the loop count as a test-time compute control. They are the teachers in this
paper.

\paragraph{Looped against untied depth.}
\citet{saunshi2025latent} compare a $k$-layer block looped $L$ times with an untied $kL$-layer model. On
synthetic reasoning problems and in language modelling they find the looped model close to the untied one and
well above a $k$-layer model. Recent scaling studies make the same comparison under tighter budgets.
\citet{wang2026smelt} match per-token compute, parameters and key--value cache between looped and unlooped
mixture-of-experts models, \citet{xiong2026truncate} fit a scaling law over model size, training tokens and
loop counts, and \citet{ekbote2026loop} vary which layers are looped and add small loop-specific low-rank
adapters to relax the weight tying. These works train the looped and untied models separately from scratch.
We start from one pretrained looped model and ask what its own unrolled, untied counterpart can reach when it
is trained towards the looped model's outputs.

\paragraph{Converting between looped and unlooped models.}
Several works convert a standard pretrained model into a recurrent one. \citet{mcleish2025retrofitted}
retrofit recurrence into pretrained language models with a curriculum over loop counts.
\citet{bae2025relaxed} tie the layers of a pretrained model and relax the tying with layer-wise low-rank
terms, and \citet{bae2025mor} learn a per-token recursion depth. We go in the other direction, from a looped
model to an untied one. The Huginn students in Section~\ref{sec:huginn} end at a similar parameterisation to
that of \citet{bae2025relaxed}, a shared block plus a low-rank term per step, reached from the looped side.

\paragraph{Distillation with looped models.}
Knowledge distillation \citep{hinton2015distilling} with intermediate hints \citep{romero2015fitnets} is the
basis of our distillation step. Two recent works distil with looped models. \citet{zhang2026loopdistill}
distil an external teacher into a looped student and build a separate target for each recurrent depth.
\citet{fan2026loopsd} construct a looped teacher from a standard model by repeating some of its layers and
distil that teacher back into the unlooped model. Our teacher is a model pretrained with recurrence, and our
student is its unrolled copy with as many layer evaluations as a chosen loop count. A stronger teacher is not
always a better one \citep{cho2019efficacy,mirzadeh2020improved}, and Section~\ref{sec:ablations} reports the
same effect for looped teachers.

\paragraph{Low-rank adaptation and merging.}
The align step uses LoRA \citep{hu2022lora}. The fuse step is task arithmetic \citep{ilharco2023editing} with
a scaling coefficient, which is the single-model case of TIES-merging \citep{yadav2023ties} without trimming.
We compare it with model soups \citep{wortsman2022model}, DARE \citep{yu2024language} and a coefficient
search \citep{oneill2025uniguard} in Appendix~\ref{app:merging}.

\paragraph{Adaptive depth.}
Adaptive computation time \citep{graves2016adaptive} and early-exit methods such as LayerSkip
\citep{elhoushi2024layerskip} reduce the depth evaluated per input at run time. They apply to a standard
stack, and so to the unrolled students here.

\section{Method}
\label{sec:method}

\subsection{Recurrent depth and its cost}
A recurrent-depth transformer applies a block $R_\theta$ of $L_r$ layers $T$ times, optionally between a
prelude $P$ of $L_p$ layers and a coda $C$ of $L_c$ layers:
\begin{equation}
e = P(x),\qquad h_s = R_\theta(h_{s-1}, e)\quad (s=1,\dots,T),\qquad y = C(h_T).
\label{eq:loop}
\end{equation}
One forward pass evaluates $L_p + T L_r + L_c$ layers per token and stores $L_p + L_r + L_c$ layers of
weights. Ouro has no prelude or coda, $L_r=24$, starts from the token embeddings ($h_0=e$) and is trained for
$T=4$. It also applies its output normalisation to the state after every loop. Huginn has $L_p=L_c=2$ and
$L_r=4$, starts from a random state $h_0$, and re-injects the prelude output $e$ at every step through a
learned adapter.

\subsection{Unrolling}
The student replaces the loop by $t$ groups $R_{\theta_1},\dots,R_{\theta_t}$ with separate parameters,
\begin{equation}
h_s = R_{\theta_s}(h_{s-1}, e)\quad (s=1,\dots,t),
\label{eq:unroll}
\end{equation}
and initialises every $\theta_s$ to the teacher's $\theta$. It evaluates $L_p + t L_r + L_c$ layers per token,
the same as the teacher at $T=t$, and stores $L_p + tL_r + L_c$ layers of weights. For Ouro we write
$K = 24t$ for the student depth.

Whether the copy reproduces the teacher depends on the model. For Huginn it does. With the per-step input
adapter copied along with the core and a fixed initial state, the unrolled network and the looped model
return identical logits (maximum absolute difference $0$; Appendix~\ref{app:unroll}). For Ouro the copy is
exact at $t=1$. For $t\ge 2$ the teacher normalises the state between loops and our student stack has a
normalisation only at its output, so the copy is only an initialisation for training. Adding the
normalisation at the group boundaries makes the copy exact at every $t$ (Appendix~\ref{app:unroll}). The
Ouro students in this paper do not use that variant. They are distilled instead.

\subsection{How much of the loop can be removed}
\label{sec:theory}
Before any training, an exactly unrolled student is the teacher stopped after $t$ loops. What training has to
supply is therefore the difference between the teacher at $t$ loops and at $T$, and this can be bounded from
properties of the teacher alone. Fix an input and write $F(h)=R_\theta(h,e)$, so that $h_s=F(h_{s-1})$. Let
$\delta_s=\lVert h_s-h_{s-1}\rVert$ be the size of the $s$-th step, $z_s$ the logits read out from $h_s$ at
one position, and $p_s=\operatorname{softmax}(z_s)$.

\begin{proposition}[Truncation]
\label{prop:trunc}
Suppose the steps shrink geometrically, $\delta_{s+1}\le\rho\,\delta_s$ for all $s\ge 1$ with $\rho<1$, and
the readout is $L$-Lipschitz along the trajectory, $\lVert z_s-z_{s'}\rVert_\infty\le L\,\lVert
h_s-h_{s'}\rVert$. Then for all $t<T$,
\begin{equation}
\lVert h_T-h_t\rVert\le\frac{\rho^{t}}{1-\rho}\,\delta_1
\qquad\text{and}\qquad
\mathrm{KL}\big(p_T\,\|\,p_t\big)\le\frac{L^2\delta_1^2}{2(1-\rho)^2}\,\rho^{2t}.
\label{eq:trunc}
\end{equation}
\end{proposition}

The step condition holds whenever $F$ is a $\rho$-contraction. The proof is a geometric sum together with
the inequality $\mathrm{KL}(\operatorname{softmax}(z)\,\|\,\operatorname{softmax}(z'))\le\tfrac12\lVert
z-z'\rVert_\infty^2$ (Appendix~\ref{app:theory}). Since the copy is one member of the student class, the
best student with $t$ blocks is at least this close to the teacher. Solving Eq.~\ref{eq:trunc} for $t$, a
student within $\varepsilon$ nats per token of the teacher exists once
\begin{equation}
t\;\ge\;t_\varepsilon=\frac{\log\!\big(L\delta_1/((1-\rho)\sqrt{2\varepsilon})\big)}{\log(1/\rho)} .
\label{eq:teps}
\end{equation}
The loop count $T$ does not appear. Under contraction the number of blocks needed is set by the target
accuracy and the rate $\rho$, so a teacher run for any number of loops can be replaced by $t_\varepsilon$
blocks, and the compute saved, $T-t_\varepsilon$ blocks per token, grows with $T$.

Some condition of this kind is necessary. \citet{telgarsky2016benefits} iterates a block of two ReLU layers,
the triangle map, $k^3+4$ times, and shows that no ReLU network with at most $k$ layers and $2^k$ nodes
comes within a constant $L_1$ distance of the result. In that construction every loop doubles distances
between nearby states, and the loop cannot be traded for fewer layers at any practical width. Loops are
compressible to the extent that later loops move the state less than earlier ones. Equilibrium models that
converge to the same state from any initialisation are in this regime \citep{anil2022path}, and we measure
how far Huginn is in it in Section~\ref{sec:analysis}.

Training can improve on the copy, and a linear model of the recurrence shows by how much. Let
$h_s=Jh_{s-1}+Be$ with eigenvalues $|\lambda_1|\ge|\lambda_2|\ge\dots$ of $J$ inside the unit disc. The copy
converges at the rate of the slowest mode, $\rho=|\lambda_1|$. Changing the two matrices of the last block
by terms of rank $k$ gives a student whose error at $t$ blocks is at most
$2\kappa\,|\lambda_{k+1}|^{t}\,\lVert h^\star-h_0\rVert$ for every input, where $h^\star$ is the fixed point
and $\kappa$ the condition number of the eigenvectors (Proposition~\ref{prop:linear},
Appendix~\ref{app:theory}). The changed block carries the $k$ slowest modes the rest of the way to their
values at $T$ loops, and the faster modes have already converged. In this model a low-rank change to an
unrolled copy stands in for the loops that were removed, and it replaces $|\lambda_1|$ by
$|\lambda_{k+1}|$ in Eq.~\ref{eq:teps}. Both statements concern agreement with the teacher. Students trained
on gold labels can exceed the teacher's accuracy, which these bounds do not address.

\subsection{Distillation}
From the copied initialisation we train all student parameters $\phi$ on a corpus of reasoning problems with
reference solutions, against a teacher $\mathcal T$ run at its full loop count:
\begin{equation}
\mathcal L(\phi)=\lambda_{\text{ce}}\,\mathbb E\big[-\log p_\phi(y^\star\mid x)\big]
+\lambda_{\text{kl}}\,\mathbb E\big[\mathrm{KL}\big(p_{\mathcal T}(\cdot\mid x)\,\|\,p_\phi(\cdot\mid x)\big)\big]
+\lambda_{\text{h}}\sum_{s}\big\lVert z^{\phi}_{s}-r_{s}\big\rVert_2^2 ,
\label{eq:loss}
\end{equation}
with $(\lambda_{\text{ce}},\lambda_{\text{kl}},\lambda_{\text{h}})=(1,1,0.1)$. The first term is cross-entropy
to the reference tokens $y^\star$, the second is the KL divergence to the teacher's next-token distribution,
and the third is a hint loss \citep{romero2015fitnets} between student hidden states $z^\phi_s$ at evenly
spaced depths and the teacher's states $r_s$ at the end of each loop. The 72- and 48-layer Ouro students are
trained for 5B tokens with Ouro-1.4B at $T=4$ as teacher. The 24-layer student is trained for 3.3B tokens
with a distilled 48-layer student as teacher. Huginn students skip this step.

\subsection{Alignment with low-rank adapters}
Six of our ten evaluation tasks are multiple-choice tasks scored by the log-likelihood of each answer option
as a continuation of the question. Neither teacher was trained to complete a question with the text of an
answer option, and both score well below their generative accuracy on such tasks. The align step adapts the
student to this output format. We freeze the student $\phi^{(0)}$ and attach a rank-$r$ update to each
attention and MLP projection of every layer, so that a frozen $W\in\mathbb R^{d_o\times d_i}$ becomes
$W+\tfrac{a}{r}BA$ with $B\in\mathbb R^{d_o\times r}$ and $A\in\mathbb R^{r\times d_i}$, $r=32$ and $a=64$.
Each unrolled group has its own adapter. The training set renders the \emph{training} split of each
multiple-choice benchmark through the evaluation harness's own prompt template, with the gold option's text
as the target (Section~\ref{sec:setup}). The objective is Eq.~\ref{eq:loss} on this set. For Ouro the KL
term uses Ouro-1.4B at $T=4$ with temperature $2$, and the hint term is kept. For Huginn the main
results use the cross-entropy term alone, and Section~\ref{sec:huginn} also reports adapters trained with a
KL term to the teacher at 32 steps.

\subsection{Fusion}
Let $\tau=\phi^{\text{ft}}-\phi^{(0)}$ be the weight update contributed by the adapter. The fused student is
\begin{equation}
\phi^\star=\phi^{(0)}+\alpha\,\tau ,\qquad \alpha=0.7 .
\label{eq:merge}
\end{equation}
This is task arithmetic \citep{ilharco2023editing} with one task vector. It is also the single-vector case
of TIES-merging \citep{yadav2023ties}. With several updates $\tau_1,\dots,\tau_n$, TIES keeps in each
$\tau_i$ the fraction $\rho$ of entries with largest magnitude, giving $\hat\tau_i$, elects for each
coordinate $j$ the sign $\sigma_j=\operatorname{sign}\big(\sum_i\hat\tau_{i,j}\big)$, and merges
\begin{equation}
\phi^\star_j=\phi^{(0)}_j+\alpha\,\frac{1}{|\mathcal A_j|}\sum_{i\in\mathcal A_j}\hat\tau_{i,j},
\qquad \mathcal A_j=\{\,i:\operatorname{sign}(\hat\tau_{i,j})=\sigma_j\,\}.
\label{eq:ties}
\end{equation}
With $n=1$ and $\rho=1$ this reduces to Eq.~\ref{eq:merge}, which is what every fused student in the paper
uses. Trimmed variants ($\rho<1$) were slightly worse (Appendix~\ref{app:merging}). We chose $\alpha=0.7$
on the 72-layer Ouro student using the evaluation suite and then kept it fixed for the 24- and 48-layer
students and for all Huginn students. Because $\tau$ has rank at most $r$ per matrix, the fused student can
be stored either as untied weights or as $\phi^{(0)}$ plus the low-rank terms.

\subsection{What the student costs}
The student and the teacher at $T=t$ perform the same number of layer evaluations per token, so their
inference compute is matched. During generation the student caches keys and values for each of its layers, as
the looped model does when it caches every loop. Ouro's option of reusing the last loop's cache while decoding
\citep{zhu2025ouro} has no counterpart in the student. The main difference is weight memory. An Ouro student holds $K$ untied layers, which is 1.4B, 2.7B and 4.0B
parameters at $K=24,48,72$ against 1.4B for the teacher, and its measured peak memory at batch size one is
$3.0$, $5.5$ and $8.0$\,GB against $2.9$\,GB. A Huginn student is the teacher plus adapters, which add
61M, 111M and 160M parameters at $t=4,8,12$ to the teacher's 3.5B if they are kept separate from the shared
block. The one-off training cost is 3.3B to 5B tokens for the Ouro distillation step and 8M to 40M tokens
for the align step, against 7.7T tokens of pretraining for Ouro \citep{zhu2025ouro}. The student is also a
standard transformer. The Ouro authors report that fixed-execution inference engines conflicted with the
model's variable-depth computation \citep{zhu2025ouro}, a constraint the unrolled student does not have.

\section{Experimental Setup}
\label{sec:setup}
\paragraph{Models.}
The teachers are Ouro-1.4B \citep{zhu2025ouro} and Huginn-3.5B \citep{geiping2025scaling}. Ouro-2.6B is used
as an alternative distillation teacher in one ablation. Ouro students have $K=24$, $48$ and $72$ layers and
are compared with Ouro-1.4B at $T=1$, $2$ and $3$. Huginn students unroll $t=4$, $8$ and $12$ copies of the
core and are compared with Huginn at the same number of recurrence steps.

\paragraph{Evaluation.}
All scores come from the lm-evaluation-harness \citep{gao2024evalharness}. The Ouro suite has ten tasks. Six
are scored zero-shot by log-likelihood over answer options: ARC-Easy and ARC-Challenge \citep{clark2018arc},
HellaSwag \citep{zellers2019hellaswag}, PIQA \citep{bisk2020piqa}, WinoGrande \citep{sakaguchi2021winogrande}
and OpenBookQA \citep{mihaylov2018openbookqa}. MMLU \citep{hendrycks2021mmlu} is scored five-shot by
log-likelihood and averaged over 53 of its subjects, the same 53 for every model. Three tasks are generative
and scored by exact match: GSM8K \citep{cobbe2021gsm8k} five-shot, and BBH \citep{suzgun2023bbh} and MMLU-Pro
\citep{wang2024mmlupro} with their default few-shot chain-of-thought prompts, averaged over subtasks. We
report the unweighted mean of the ten task scores. Huginn is evaluated on the six zero-shot multiple-choice
tasks.

Scores use the first 500 examples of each task or subtask, with the following exceptions, which we could not
re-run. The Ouro teacher at $T=1,2,3$ was scored on the first 200 examples of the six multiple-choice tasks
and GSM8K, and the 72-layer Ouro student before alignment on the first 50 examples of the six multiple-choice
tasks. For the 72-layer comparison, where the margin is smallest, we also report scores with every task at
200 examples for both models. The spread over training seeds is $0.003$ on the ten-task mean at $K=72$
(Appendix~\ref{app:seeds}).

\paragraph{Training data.}
The distillation corpus is built from public mathematics, science and code reasoning datasets with reference
solutions. Examples whose prompt overlaps an evaluation test set by a 13-gram exact match or a MinHash
near-duplicate are removed. The alignment set for Ouro has 40{,}327 gold-labelled multiple-choice examples
from training splits (ARC-Easy 2{,}251, ARC-Challenge 1{,}119, HellaSwag 8{,}000, PIQA 8{,}000, WinoGrande
8{,}000, OpenBookQA 4{,}957 and the MMLU auxiliary training set 8{,}000) and a small slice of the reasoning
corpus. Each example is rendered with the harness's prompt template for its task, so the training prompts have
the form of the evaluation prompts and are drawn from disjoint splits. The Huginn alignment set is the same
without MMLU (32{,}327 examples). Appendix~\ref{app:details} gives the hyperparameters.

\section{Results}
\label{sec:results}

\begin{figure}[t]\centering
\includegraphics[width=\linewidth]{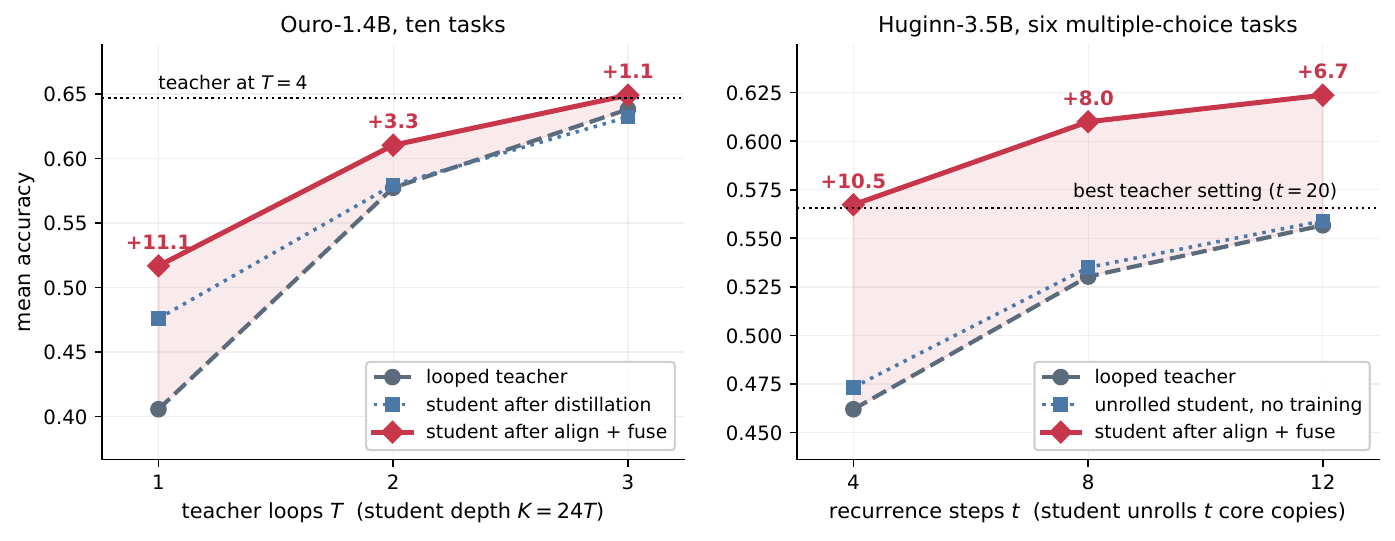}
\caption{\textbf{Students against the looped teacher at the same number of layer evaluations.} Left: Ouro-1.4B
on the ten-task suite. Right: Huginn-3.5B on six multiple-choice tasks. Labels give the student's margin over
the teacher in points. The dotted line is the teacher at its full loop count (Ouro) or at its best recurrence
count (Huginn).}
\label{fig:headline}
\end{figure}

\subsection{Ouro}
\label{sec:ouro}
Table~\ref{tab:frontier} gives the ten-task mean at each depth. The fused students exceed the teacher at the
same number of layer evaluations by $11.1$ points at 24 layers and $3.3$ points at 48. At 72 layers the fused
student scores $0.649$, above the teacher at three loops ($0.638$) and level with the teacher at its full four
loops ($0.647$), which costs a third more layer evaluations. With every task at 200 examples for both models
the 72-layer comparison is $0.654$ against $0.638$.

The steps contribute differently across depths. At 24 layers the distilled student is already $7.0$ points
above the teacher at one loop. The teacher's first-loop output is what a model trained for four loops happens
to produce after one, while the student has been trained to do as well as it can in 24 layers. At 48 and 72
layers the distilled student is within a point of the teacher, and the margin comes from alignment and
fusion, which together add $4.1$, $3.1$ and $1.7$ points at $K=24$, $48$ and $72$. The margin over the
teacher shrinks with depth because the teacher itself has little left to gain. It improves by $17$ points
from one loop to two, by $6$ from two to three and by under $1$ from three to four.

\begin{table}[t]\centering\small
\caption{\textbf{Ouro-1.4B: students against the teacher at matched layer evaluations} (ten-task mean).
\emph{Distilled} is the student after the distillation step, \emph{+\,LoRA} after alignment, and
\emph{+\,fusion} after merging the adapter at $\alpha=0.7$. $\Delta$ is the fused student minus the teacher
in points. Sample sizes are given in Section~\ref{sec:setup}.}
\label{tab:frontier}
\begin{tabular}{cccccccc}
\toprule
\rowcolor{hdrgray}
layer evals & teacher loops & teacher & student params & distilled & +\,LoRA & +\,fusion & $\Delta$ \\
\midrule
24 & $T=1$ & 0.4055 & 1.4B & 0.4759 & 0.5012 & \cellcolor{ourhl}\textbf{0.5167} & \cellcolor{ourhl}$+11.1$ \\
48 & $T=2$ & 0.5773 & 2.7B & 0.5795 & 0.5974 & \cellcolor{ourhl}\textbf{0.6104} & \cellcolor{ourhl}$+3.3$ \\
72 & $T=3$ & 0.6382 & 4.0B & 0.6322 & 0.6426 & \cellcolor{ourhl}\textbf{0.6492} & \cellcolor{ourhl}$+1.1$ \\
96 & $T=4$ & 0.6469 & \multicolumn{5}{c}{} \\
\bottomrule
\end{tabular}
\end{table}

\subsection{Huginn}
\label{sec:huginn}
Huginn differs from Ouro in what is looped (a four-layer core, not the whole stack), in how the input enters
the loop (re-injected at every step) and in the range of loop counts it was trained for. Its unroll is exact,
so the student before training is the teacher with a fixed initial state, and the pipeline has no
distillation step. Table~\ref{tab:huginn} gives the six-task mean. Adapters trained on gold labels raise the
student by $3.5$ to $7.8$ points and fusion adds a further $1.6$ to $3.0$. The fused students exceed the
teacher at the same recurrence count by $10.5$, $8.0$ and $6.7$ points at $t=4$, $8$ and $12$. The teacher's
own accuracy on these tasks saturates as steps are added. It reaches $0.566$ at 20 steps and $0.561$ at its
default 32, and the 8- and 12-step students score above both ($0.610$ and $0.624$).

Since the base is the teacher itself and the adapter update is low-rank, each fused Huginn student is the
looped model with one additional low-rank term per step and per layer. Kept in that form it stores the
teacher's 3.5B parameters once and adds $1.7\%$, $3.1\%$ and $4.5\%$ at $t=4$, $8$ and $12$.

\begin{table}[t]\centering\small
\caption{\textbf{Huginn-3.5B: students against the teacher at the same recurrence count} (mean over six
zero-shot multiple-choice tasks, 500 examples each). \emph{Unrolled} is the student before any training.
The teacher reaches $0.566$ at $t=20$ and $0.561$ at $t=32$.}
\label{tab:huginn}
\begin{tabular}{ccccccc}
\toprule
\rowcolor{hdrgray}
steps $t$ & teacher & unrolled & +\,LoRA & +\,fusion & $\Delta$ & adapter params \\
\midrule
4  & 0.4620 & 0.4733 & 0.5510 & \cellcolor{ourhl}\textbf{0.5673} & \cellcolor{ourhl}$+10.5$ & 61M \\
8  & 0.5303 & 0.5350 & 0.5857 & \cellcolor{ourhl}\textbf{0.6100} & \cellcolor{ourhl}$+8.0$ & 111M \\
12 & 0.5567 & 0.5590 & 0.5937 & \cellcolor{ourhl}\textbf{0.6237} & \cellcolor{ourhl}$+6.7$ & 160M \\
\bottomrule
\end{tabular}
\end{table}

\paragraph{Gold labels and the teacher's signal.}
The adapters in Table~\ref{tab:huginn} are trained on gold labels, which says nothing about what the looped
teacher itself can supply. Table~\ref{tab:huginn-signal} repeats the align step with three objectives. The
first is the gold-label term alone, as above. The second is the KL term alone, with the output distribution
of the teacher at 32 steps as the only target on the answer positions. The third is their sum.

\begin{figure}[t]\centering
\includegraphics[width=0.62\linewidth]{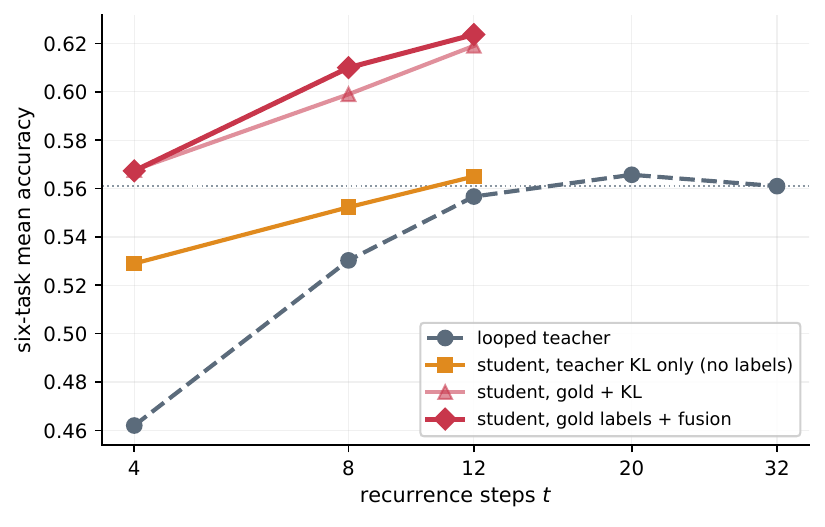}
\caption{\textbf{Huginn-3.5B students against the teacher's recurrence sweep} (six-task mean). The dotted
line marks the teacher at 32 steps. Students trained on the 32-step teacher's output distribution with no
labels reach that level at 12 steps. The gold-label students are those of Table~\ref{tab:huginn} and the
other two those of Table~\ref{tab:huginn-signal}.}
\label{fig:huginn-sweep}
\end{figure}

With no labels, the students reach $0.529$, $0.552$ and $0.565$ at $t=4$, $8$ and $12$. The 4-step student
is level with the teacher at 8 steps ($0.528$) and $6.9$ points above the teacher at 4. The 12-step student
is level with the teacher at 32 steps ($0.561$, Fig.~\ref{fig:huginn-sweep}). The only target in this arm is what the teacher computes
with more loops, so the gain comes from the teacher's additional loops. Gold labels are worth a further $2.1$ to
$3.9$ points before fusion. With both terms the adapter alone reaches $0.568$, $0.599$ and $0.619$, which is
within $0.5$ points of the fused gold-label students at $t=4$ and $12$ and $2.0$ below at $t=8$. Fusion
changes the two arms that contain the KL term by under one point and raises the gold-label arm by $1.3$ to
$3.5$, so the teacher term and the reduced merge scale appear to do the same job of holding the adapted model
near its base.

\begin{table}[t]\centering\small
\caption{\textbf{Huginn-3.5B: gold labels against the teacher's signal in the align step} (six-task mean,
500 examples each). The KL target is the teacher at 32 steps. The gold-label columns are a second run of the
setting in Table~\ref{tab:huginn}. The teacher column is the teacher at $t$ steps in this run, whose initial
state is random.}
\label{tab:huginn-signal}
\begin{tabular}{cccccccc}
\toprule
\rowcolor{hdrgray}
 & & \multicolumn{2}{c}{KL only} & \multicolumn{2}{c}{gold only} & \multicolumn{2}{c}{gold + KL} \\
\rowcolor{hdrgray}
steps $t$ & teacher & LoRA & fused & LoRA & fused & LoRA & fused \\
\midrule
4  & 0.4597 & 0.5290 & 0.5237 & 0.5497 & 0.5630 & 0.5677 & 0.5580 \\
8  & 0.5280 & 0.5523 & 0.5540 & 0.5913 & 0.6193 & 0.5990 & 0.5987 \\
12 & 0.5590 & 0.5650 & 0.5663 & 0.5880 & 0.6227 & 0.6190 & 0.6210 \\
\bottomrule
\end{tabular}
\end{table}

\paragraph{Per-step against shared adapters.}
The Huginn students differ from the looped model in two ways. They carry adapters trained on the alignment
set, and the adapters are separate for each step. A looped control with the same adapter budget separates
the two. We keep the core shared across steps, attach a single adapter of rank $32t$ to it, which has the
parameter count of $t$ rank-32 adapters, and train and fuse it with the settings of the gold-label students
(Table~\ref{tab:huginn-tied}). At 4 and 8 steps the shared adapter is level with the per-step adapters after
fusion ($0.567$ against $0.563$, and $0.616$ against $0.619$). At these depths the gain over the teacher
comes from the align and fuse steps and does not depend on untying. A shared adapter merges into the shared
core, so this model has exactly the teacher's parameter count and is $10.7$ and $8.8$ points more accurate
than the teacher at the same step count. At 12 steps the shared adapter is $3.5$ points behind the per-step
adapters before fusion and $2.9$ behind after it. Its fused accuracy falls by $2.3$ points between 8 and 12
steps while the per-step students' holds. Separate parameters for each step start to matter as the
recurrence grows.

\begin{table}[t]\centering\small
\caption{\textbf{Huginn-3.5B: per-step adapters against one shared adapter of the same size} (six-task mean,
500 examples each, gold-label objective). The shared adapter has rank $32t$ and is applied at every step of
the looped core. The per-step columns are the gold-label columns of Table~\ref{tab:huginn-signal}, and
$\Delta$ is per-step minus shared after fusion, in points.}
\label{tab:huginn-tied}
\begin{tabular}{ccccccc}
\toprule
\rowcolor{hdrgray}
 & & \multicolumn{2}{c}{per-step, rank 32} & \multicolumn{2}{c}{shared, rank $32t$} & \\
\rowcolor{hdrgray}
steps $t$ & teacher & LoRA & fused & LoRA & fused & $\Delta$ \\
\midrule
4  & 0.4597 & 0.5497 & 0.5630 & 0.5517 & 0.5670 & $-0.4$ \\
8  & 0.5280 & 0.5913 & 0.6193 & 0.5770 & 0.6160 & $+0.3$ \\
12 & 0.5590 & 0.5880 & 0.6227 & 0.5527 & 0.5933 & $+2.9$ \\
\bottomrule
\end{tabular}
\end{table}

\subsection{Controls}
\label{sec:controls}
\begin{figure}[t]\centering
\includegraphics[width=\linewidth]{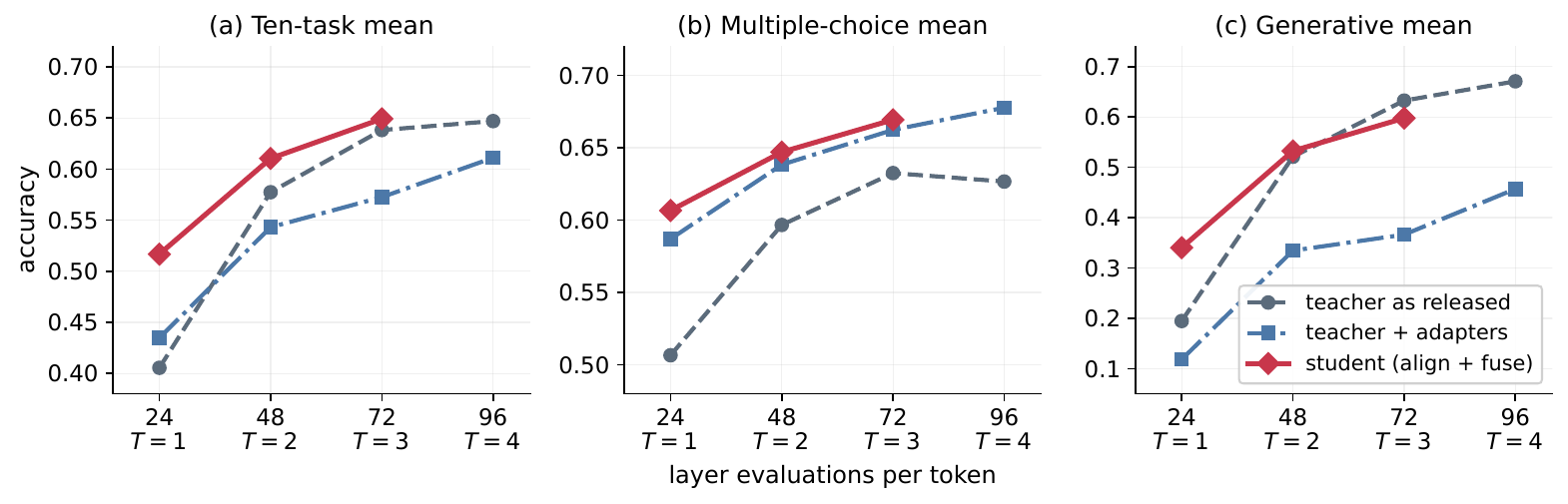}
\caption{\textbf{The looped teacher with adapters trained on the alignment set}, against the released
teacher and the fused students at matched layer evaluations. \textbf{(a)} Ten-task mean. \textbf{(b)} Mean
of the six zero-shot multiple-choice tasks. \textbf{(c)} Mean of GSM8K, BBH and MMLU-Pro.}
\label{fig:control}
\end{figure}

\paragraph{Aligning the teacher.}
The students are fine-tuned on training splits of six evaluation tasks and the teacher in
Table~\ref{tab:frontier} is not, so the comparison could reflect familiarity with the answer format. We
therefore aligned the looped teacher as well. We trained rank-32 adapters on Ouro-1.4B with the same
alignment set, token budget and learning rate, one adapter for each loop count, trained and evaluated at that
loop count. Because the block is shared, each adapter is shared across the loops. The objective is the
gold-label term of Eq.~\ref{eq:loss}, and the aligned teacher is evaluated without fusion. It scores $0.435$,
$0.543$, $0.573$ and $0.611$ at $T=1$ to $4$ (Fig.~\ref{fig:control}a), and the fused students exceed it by
$8.2$, $6.7$ and $7.7$ points at matched layer evaluations.

The two task groups move in opposite directions (Fig.~\ref{fig:control}b,c). The aligned teacher's multiple-choice mean rises from
$0.507$, $0.597$ and $0.632$ to $0.587$, $0.638$ and $0.662$ at $T=1$, $2$ and $3$, which is $2.0$, $0.9$ and
$0.7$ points below the fused students. Its generative mean falls from $0.195$, $0.521$ and $0.632$ to
$0.119$, $0.335$ and $0.366$. Format alignment thus brings the looped model's multiple-choice accuracy to
within two points of the students', and with gold labels alone it costs the looped model $8$ to $27$ points
of generative accuracy. The students keep theirs, with a distillation term in the align objective and the
adapter merged at a reduced scale.

\paragraph{Initialisation.}
A 72-layer network trained from random initialisation on the alignment set reaches $0.245$ on the ten-task
mean, so the alignment data alone does not produce the students' scores. Adding Gaussian weight noise at a
relative scale of $5\%$ to the 72-layer student before alignment gives $0.646$ after LoRA, against $0.643$
without noise, which is within the seed spread.

\subsection{Ablations}
\label{sec:ablations}
\paragraph{Low-rank against full fine-tuning.}
Table~\ref{tab:mechanism} varies the align step at 72 layers. Training all weights with the same objective
at a learning rate of $10^{-6}$ leaves the mean where it was ($0.628$ against $0.632$), while the rank-32
adapter, trained at $2\times10^{-4}$, raises it to $0.643$.

\paragraph{A larger teacher.}
Replacing Ouro-1.4B by Ouro-2.6B as the source of soft labels in the align step does not help. With 200
examples per task Ouro-2.6B scores $0.681$ at four loops against $0.651$ for Ouro-1.4B, yet the adapter
trained against it leaves the student where it started ($0.632$), and full fine-tuning against it lowers
the student to $0.622$.

\begin{table}[t]\centering\small
\caption{\textbf{Align step at 72 layers} (ten-task mean). The first row is the student after distillation.}
\label{tab:mechanism}
\begin{tabular}{lcc}
\toprule
\rowcolor{hdrgray}
update & soft labels from Ouro-1.4B & soft labels from Ouro-2.6B \\
\midrule
none (distilled student) & 0.6322 & 0.6322 \\
all weights (learning rate $10^{-6}$) & 0.6283 & 0.6224 \\
rank-32 adapter & 0.6426 & 0.6323 \\
\rowcolor{ourhl} rank-32 adapter, fused at $\alpha=0.7$ & \textbf{0.6492} & \\
\bottomrule
\end{tabular}
\end{table}

\paragraph{Which teacher for the align step.}
Table~\ref{tab:teacher} repeats the align step for the 48-layer student with different sources of soft
labels. With gold labels in the objective the choice makes little difference. The released Ouro teacher, the
fused 72-layer student and the unfused 72-layer student give $0.597$, $0.597$ and $0.594$ after LoRA. With
the gold-label term removed the choice matters. The fused 72-layer student is the best teacher ($0.588$),
ahead of the looped model at three loops ($0.566$) and at four ($0.554$). Of the two looped teachers the
stronger gives the weaker student, the pattern reported for standard distillation by
\citet{cho2019efficacy} and \citet{mirzadeh2020improved}, and a feed-forward student one size up is a better
source of soft labels for a feed-forward student than the looped model at either loop count.

\begin{table}[t]\centering\small
\caption{\textbf{Source of soft labels in the align step, 48-layer student} (ten-task mean).}
\label{tab:teacher}
\begin{tabular}{lccc}
\toprule
\rowcolor{hdrgray}
soft labels from & gold + KD, LoRA & gold + KD, fused & KD only, LoRA \\
\midrule
Ouro-1.4B at $T=4$ & 0.5974 & \textbf{0.6104} & 0.5536 \\
Ouro-1.4B at $T=3$ & & & 0.5655 \\
72-layer student, fused & 0.5965 & 0.6084 & \textbf{0.5884} \\
72-layer student, LoRA only & 0.5944 & & \\
\bottomrule
\end{tabular}
\end{table}

\paragraph{Fusion rule.}
Scaling the adapter update by $0.7$ performs on a par with a uniform soup of four adapters ($0.651$) and
with a searched combination of them ($0.652$), and it needs one adapter. Appendix~\ref{app:merging} gives
the comparison.

\section{Analysis}
\label{sec:analysis}

\begin{figure}[t]\centering
\includegraphics[width=\linewidth]{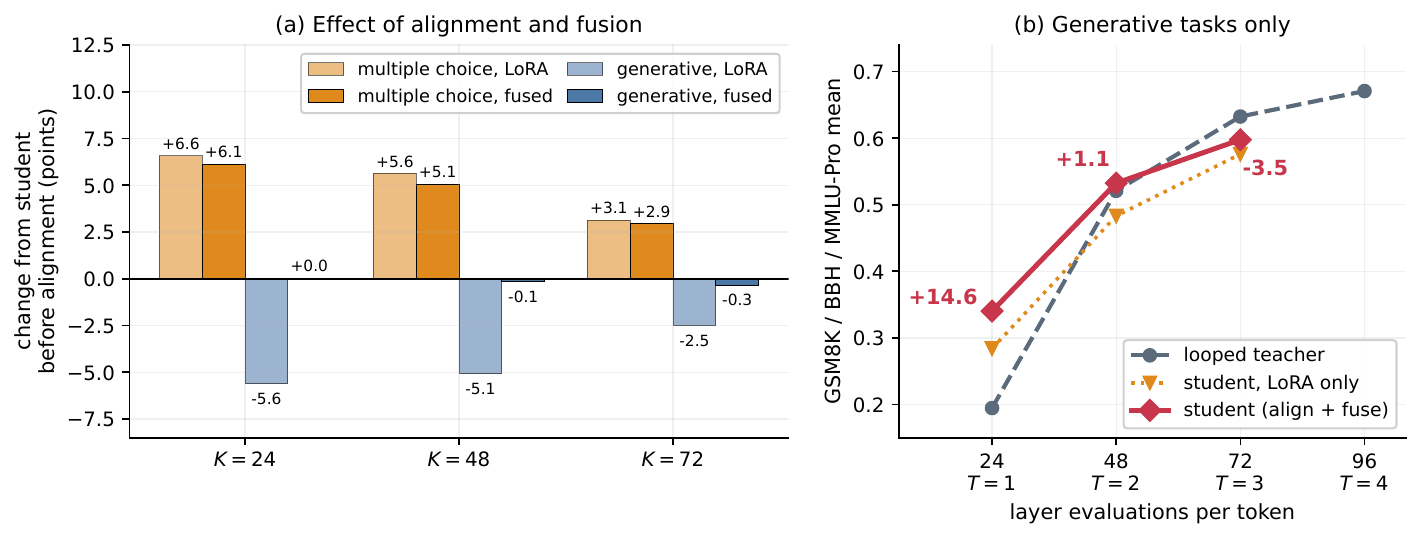}
\caption{\textbf{(a)} Change in the multiple-choice mean (six tasks) and the generative mean (GSM8K, BBH,
MMLU-Pro) relative to the student before alignment, after LoRA and after fusion. \textbf{(b)} Generative
tasks only. Labels are the fused student's margin over the teacher in points.}
\label{fig:analysis}
\end{figure}

\paragraph{Where the gains and losses are.}
Fig.~\ref{fig:analysis}(a) splits the effect of the align and fuse steps by task type. The adapter raises
the multiple-choice mean by $6.6$, $5.6$ and $3.1$ points at $K=24$, $48$ and $72$ and lowers the
generative mean by $5.6$, $5.1$ and $2.5$. Scaling the update to $0.7$ keeps $6.1$, $5.1$ and $2.9$ points
of the multiple-choice gain and brings the generative mean back to within $0.4$ points of the student before
alignment. The generative tasks are more sensitive to the size of the update than the multiple-choice tasks
are, so a reduced scale recovers one without giving up the other. The per-task results are in
Appendix~\ref{app:pertask}. Against the teacher at matched layer evaluations the fused students are ahead on
ARC-Easy, ARC-Challenge, PIQA and WinoGrande at every depth, and behind on OpenBookQA.

\paragraph{Generative reasoning.}
On GSM8K, BBH and MMLU-Pro alone (Fig.~\ref{fig:analysis}b) the fused students score $0.340$, $0.533$ and
$0.598$ against $0.195$, $0.521$ and $0.632$ for the teacher at one, two and three loops. They are $14.6$
and $1.1$ points ahead at 24 and 48 layers and $3.5$ points behind at 72. On multi-step generative problems
the third loop of the shared block is worth more than a third untied group trained with our budget, and the
student's lead on the ten-task mean at 72 layers comes from the multiple-choice tasks.

\begin{figure}[t]\centering
\includegraphics[width=0.92\linewidth]{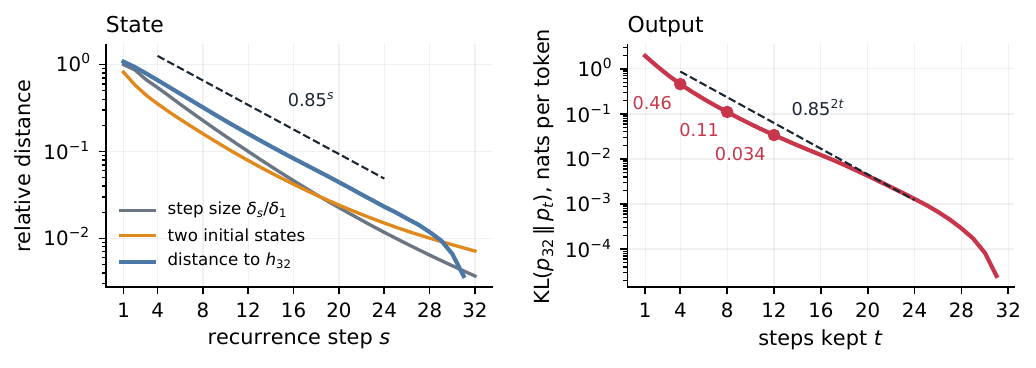}
\caption{\textbf{Contraction of the Huginn-3.5B recurrence} (240 prompts, means over token positions).
Left: the step size, the distance between two runs with different random initial states, and the distance
to the state at 32 steps, each relative to its starting value. Right: divergence of the output at $t$ steps
from the output at 32 steps. Dashed lines show the slopes $0.85^{s}$ and $0.85^{2t}$.}
\label{fig:contraction}
\end{figure}

\paragraph{The loop contracts.}
Section~\ref{sec:theory} ties what can be removed from the loop to how fast the recurrence contracts. We
measured this for Huginn on 240 prompts from the alignment set, running the model for 32 steps from a zero
initial state and recording the state after every step (Fig.~\ref{fig:contraction}). The step size
$\delta_s$ shrinks at every step, by a factor between $0.74$ and $0.87$, and a fit over steps 4 to 24 gives
$0.83$ per step. Two runs started from independent draws of the model's random initial state approach each
other at $0.85$ per step, and at step 12 they are $8\%$ as far apart as at the start, so the limit does not
depend on where the recurrence begins. The distance to the 32-step state also falls at $0.85$ per step.
Proposition~\ref{prop:trunc} then predicts that the divergence from the 32-step output falls at the square
of that rate, $0.72$ per step, and the measured rate is $0.75$. The divergence is $0.46$, $0.11$ and
$0.034$ nats per token at 4, 8 and 12 steps. Removing the last 20 of the 32 steps therefore costs $0.034$
nats per token before any training, and each block kept beyond that removes about a quarter of what
remains. The ratio $\lVert z_{32}-z_s\rVert_\infty/\lVert h_{32}-h_s\rVert$ stays between $0.11$ and $0.13$
at every step, in line with the Lipschitz condition. The constant in Eq.~\ref{eq:trunc} is conservative. With
these measurements it exceeds the observed divergence by more than two orders of magnitude, so the bound is
informative about the rate and not about the level.

\begin{figure}[t]\centering
\includegraphics[width=\linewidth]{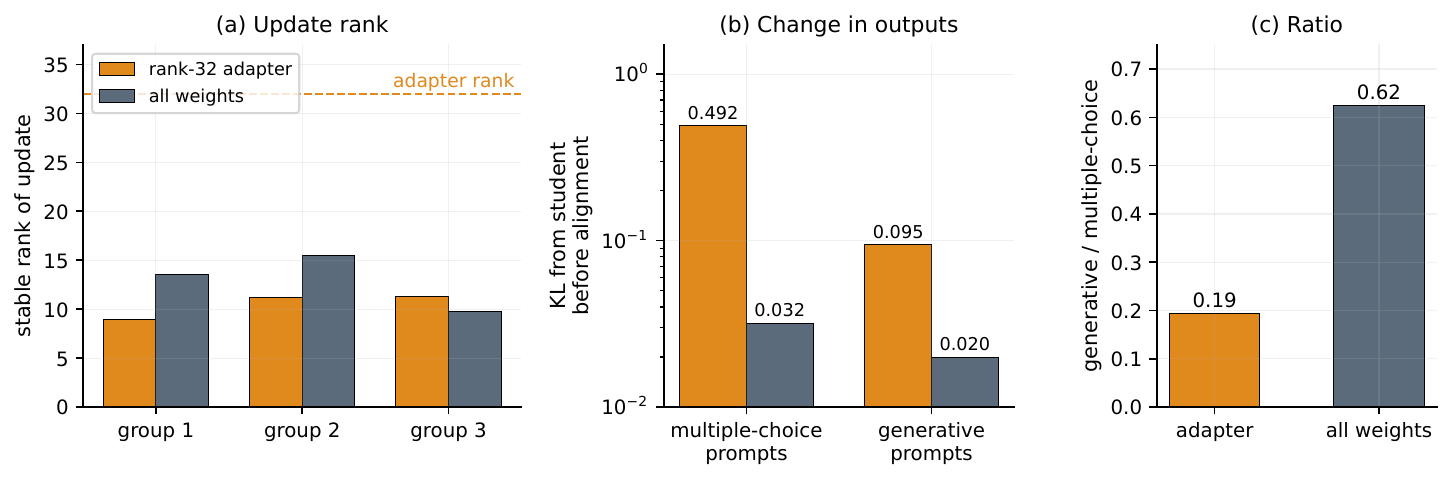}
\caption{\textbf{The align-step update at 72 layers}, for the rank-32 adapter and for full fine-tuning.
\textbf{(a)} Stable rank of the weight update, averaged over the matrices of each unrolled group.
\textbf{(b)} KL divergence per token from the student before alignment. \textbf{(c)} Ratio of the
divergence on generative prompts to that on multiple-choice prompts.}
\label{fig:whylora}
\end{figure}

\paragraph{The align update is low-rank.}
We measured the weight update produced by full fine-tuning in the align step at 72 layers
(Fig.~\ref{fig:whylora}a). Its stable rank $\lVert\Delta\rVert_F^2/\lVert\Delta\rVert_2^2$ averages
$13$ per matrix, out of a possible $2048$. The LoRA update averages $10.5$ of its cap of $32$. A rank-32
adapter therefore has enough capacity for the update that full fine-tuning finds. We also computed the KL
divergence between each fine-tuned model and the student before alignment, on multiple-choice prompts and on
GSM8K prompts (Fig.~\ref{fig:whylora}b). The two runs use different learning rates ($2\times10^{-4}$ for the
adapter and $10^{-6}$ for full fine-tuning), so the absolute values are not comparable, and we report the
ratio (Fig.~\ref{fig:whylora}c). For LoRA the divergence on generative prompts is $0.19$ of that on
multiple-choice prompts. For full fine-tuning it is $0.62$.

One reading of these measurements is that after unrolling there is little to learn and much to keep. The
groups start as copies of one block, and the per-loop change in the teacher's hidden state shrinks quickly
with the loop index (Appendix~\ref{app:refinement}), so the correction each group needs is small. A low-rank
update on a frozen base can add that correction without disturbing the rest. We offer this as a hypothesis
that fits the measurements.

\section{Discussion}
\label{sec:discussion}
Looping and unrolling sit at two ends of one trade. A looped model spends layer evaluations to save
parameters, and its unrolled student spends parameters to save layer evaluations at a given quality. The
Ouro authors report that their 1.4B model at four loops matches standard transformers of about 4B parameters
on most benchmarks \citep{zhu2025ouro}. The 72-layer student is a standard 4.0B-parameter transformer that
matches the same model at four loops with three quarters of the layer evaluations, so the two views agree
on where a 4B-parameter feed-forward model of this family sits. Appendix~\ref{app:dense} places the students
next to public feed-forward models of similar size. They are level with or above those models at 1.4B and
2.7B parameters and one to two points below the two closest in size at 4.0B. Which end to use depends on the deployment.
Unrolling suits settings where compute per token is the constraint and weights are cheap to hold, and
shallow operating points, where the looped model is weakest. For Huginn the choice is less sharp, because
the student can be kept as a shared block with per-step adapters, and at 4 and 8 steps a single shared
adapter does as well and leaves the parameter count unchanged.

The results have limits that follow from the setup. The comparison is at matched layer evaluations, not
matched parameters. The largest gains are on multiple-choice tasks whose training splits are used in the
align step, and on generative reasoning the 72-layer student is behind the three-loop teacher. The Huginn
experiments cover multiple-choice tasks only. The scale $\alpha$ was selected on the evaluation suite at one
depth, and some of the Ouro scores rest on 200 or 50 examples per task, as listed in
Section~\ref{sec:setup}.

\section{Conclusion}
A pretrained looped transformer can be unrolled into a feed-forward student that matches or exceeds it at
the same number of layer evaluations. For Huginn, where the unroll is exact, per-step low-rank adapters are
enough, and up to 8 steps one adapter shared across the steps does as well. For Ouro, a distillation step of a few billion tokens comes first. In both families, aligning the
student to the answer format with a low-rank adapter and merging it at a reduced scale raises multiple-choice
accuracy without lowering generative accuracy. The student pays in weight memory for what the teacher pays
in loops.

\bibliographystyle{plainnat}
\bibliography{pld_arxiv}

\appendix

\section{Training details}
\label{app:details}
Table~\ref{tab:hparams} lists the hyperparameters of each stage. All runs use AdamW in bf16 precision.
In the Ouro align step the adapters cover the query, key, value and output projections of attention and
the gate, up and down projections of the MLP in every layer, which is 90.8M trainable parameters at
$K=72$ out of 3.99B. In the Huginn align step they cover the attention and MLP projections of the prelude,
every unrolled core copy and the coda. The Huginn batch size was reduced as the student grew (32, 16 and 8
sequences at $t=4$, $8$ and $12$), so deeper students take more optimiser steps for the same token budget.
The Huginn arms with a KL term (Table~\ref{tab:huginn-signal}) use the teacher at 32 steps, temperature 1
and weight 1, with the KL averaged over the answer positions. All other settings are those of the Huginn
align column.

\begin{table}[h]\centering\small
\caption{Hyperparameters.}
\label{tab:hparams}
\begin{tabular}{lccc}
\toprule
\rowcolor{hdrgray}
 & Ouro distil & Ouro align & Huginn align \\
\midrule
trained parameters & all & rank-32 adapters & rank-32 adapters \\
LoRA rank / scale / dropout & & 32 / 64 / 0.05 & 32 / 64 / 0.05 \\
$(\lambda_{\text{ce}},\lambda_{\text{kl}},\lambda_{\text{h}})$ & $(1,1,0.1)$ & $(1,1,0.1)$ & $(1,0,0)$ \\
KD temperature & 1 & 2 & \\
KD teacher & Ouro-1.4B, $T=4$ $^\dagger$ & Ouro-1.4B, $T=4$ & \\
learning rate & $1\times10^{-5}$ & $2\times10^{-4}$, cosine & $5\times10^{-5}$, cosine \\
warm-up steps & & 100 & 100 \\
sequence length & 16{,}384 & 4{,}096 (packed) & 512 \\
training tokens & 5B (3.3B at $K=24$) & 40M & 8M \\
\bottomrule
\end{tabular}\\[3pt]
{\footnotesize $^\dagger$ The 24-layer student uses a distilled 48-layer student as teacher.}
\end{table}

\section{Exactness of the unroll}
\label{app:unroll}
\paragraph{Huginn.}
We compared the logits of the unrolled student with those of the looped model run from the same fixed
initial state, in 32-bit precision. The maximum absolute difference is $0$ at $t=4$, $8$ and $12$. The released
model draws its initial state at random, which is why the teacher and the untrained unrolled student in
Table~\ref{tab:huginn} differ by up to a point.

\paragraph{Ouro.}
Ouro applies the final normalisation of its stack to the hidden state after every loop and passes the
normalised state to the next loop. A plain stack of $K$ copied layers with one output normalisation
reproduces this at $T=1$ and not beyond. With randomly initialised weights in 32-bit precision, the maximum
logit difference between the looped model and the plain copy is $0$ at $T=1$ and of the order of the logits
themselves at $T=2$ to $4$. Inserting the normalisation after every 24 layers brings the difference to $0$
at every $T$. The students reported in this paper use the plain stack and are distilled.

\section{Per-task results}
\label{app:pertask}
\begin{figure}[h]\centering
\includegraphics[width=0.92\linewidth]{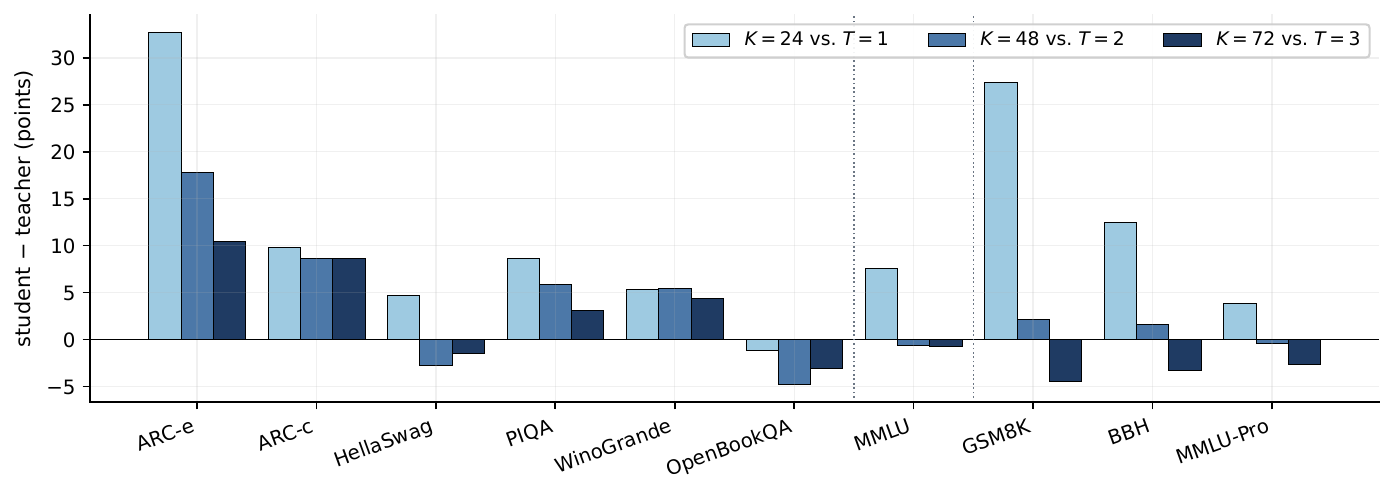}
\caption{Fused student minus teacher at matched layer evaluations, per task.}
\label{fig:pertask}
\end{figure}

Table~\ref{tab:pertask} gives the score on each task behind Table~\ref{tab:frontier} and
Fig.~\ref{fig:analysis}, and Fig.~\ref{fig:pertask} plots the fused student's margin over the teacher.

\begin{table}[h]\centering\footnotesize
\setlength{\tabcolsep}{3.6pt}
\caption{Per-task scores for Ouro-1.4B and its students. ARC-e to OpenBookQA are zero-shot multiple choice,
MMLU is five-shot, and GSM8K, BBH and MMLU-Pro are generative. Sample sizes as in Section~\ref{sec:setup}.}
\label{tab:pertask}
\begin{tabular}{lccccccccccc}
\toprule
\rowcolor{hdrgray}
 & ARC-e & ARC-c & HSwag & PIQA & WinoG & OBQA & MMLU & GSM8K & BBH & M-Pro & mean \\
\midrule
teacher $T=1$ & .445 & .380 & .525 & .710 & .600 & .380 & .431 & .200 & .200 & .184 & .406 \\
teacher $T=2$ & .640 & .460 & .640 & .765 & .625 & .450 & .631 & .690 & .507 & .366 & .577 \\
teacher $T=3$ & .745 & .515 & .635 & .795 & .650 & .455 & .690 & .775 & .665 & .457 & .638 \\
teacher $T=4$ & .774 & .502 & .592 & .806 & .672 & .414 & .697 & .810 & .711 & .491 & .647 \\
\midrule
$K=24$ distilled & .642 & .410 & .524 & .756 & .586 & .354 & .467 & .456 & .344 & .220 & .476 \\
$K=24$ +\,LoRA & .764 & .502 & .582 & .790 & .656 & .372 & .494 & .380 & .292 & .180 & .501 \\
$K=24$ +\,fusion & .772 & .478 & .572 & .796 & .654 & .368 & .507 & .474 & .325 & .222 & .517 \\
\midrule
$K=48$ distilled & .720 & .478 & .570 & .792 & .642 & .376 & .616 & .732 & .517 & .353 & .580 \\
$K=48$ +\,LoRA & .828 & .554 & .620 & .824 & .686 & .404 & .609 & .628 & .490 & .332 & .597 \\
$K=48$ +\,fusion & .818 & .546 & .612 & .824 & .680 & .402 & .624 & .712 & .523 & .362 & .610 \\
\midrule
$K=72$ distilled & .780 & .540 & .620 & .800 & .700 & .400 & .679 & .740 & .645 & .417 & .632 \\
$K=72$ +\,LoRA & .852 & .592 & .628 & .834 & .694 & .428 & .670 & .714 & .601 & .412 & .643 \\
$K=72$ +\,fusion & .850 & .602 & .620 & .826 & .694 & .424 & .683 & .730 & .632 & .431 & .649 \\
\bottomrule
\end{tabular}
\end{table}

\section{Seeds}
\label{app:seeds}
The align step was repeated with different seeds. At $K=72$ three runs give $0.6426$, $0.6412$ and $0.6467$
after LoRA (mean $0.6435$, standard deviation $0.0029$). At $K=48$ two runs give $0.5974$ and $0.5927$, and
at $K=24$ two runs give $0.5012$ and $0.4920$. The aligned teacher at $T=3$ was trained three times and
scores $0.5725$, $0.5889$ and $0.5817$.

\section{Fusion variants}
\label{app:merging}
\begin{figure}[h]\centering
\includegraphics[width=0.45\linewidth]{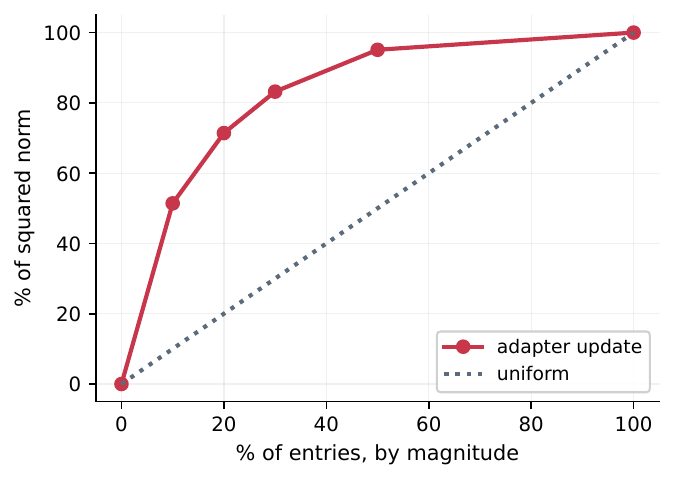}
\caption{Share of the adapter update's squared norm held by its largest entries at $K=72$. The top $30\%$
of entries hold $83\%$.}
\label{fig:concentration}
\end{figure}

Table~\ref{tab:merging} compares fusion rules at $K=72$. Magnitude trimming before scaling gives slightly
lower scores than scaling alone. A uniform soup and a coefficient search combine four adapters (ranks 16,
32 and 64 on the alignment set, and one adapter trained on generative data) and land within the seed spread
of the single scaled adapter. Summing the four updates without a global scale, with or without DARE's random
drop and rescale, overshoots and collapses on the generative tasks. The adapter update is concentrated in a
minority of entries (Fig.~\ref{fig:concentration}), but removing the small entries did not help here.

\begin{table}[h]\centering\small
\caption{Fusion rules at $K=72$ (ten-task mean, 500 examples per task unless noted).}
\label{tab:merging}
\begin{tabular}{lc}
\toprule
\rowcolor{hdrgray}
rule & ten-task mean \\
\midrule
LoRA, no fusion ($\alpha=1$) & 0.6426 \\
\rowcolor{ourhl} scaled, $\alpha=0.7$ (used throughout) & 0.6492 \\
trimmed to the top 30\% of entries, $\alpha=1.0$ & 0.6459 \\
trimmed to the top 50\% of entries, $\alpha=0.85$ & 0.6461 \\
uniform soup of four adapters & 0.6514 \\
coefficient search over four adapters & 0.6524 \\
sum of four updates, no scale (200 examples) & 0.406 \\
DARE, drop rate 0.5, then sum (200 examples) & 0.360 \\
\bottomrule
\end{tabular}
\end{table}

\section{Proofs for Section~\ref{sec:theory}}
\label{app:theory}
\begin{lemma}
\label{lem:kl}
For $z,z'\in\mathbb R^V$, $\mathrm{KL}\big(\operatorname{softmax}(z)\,\|\,\operatorname{softmax}(z')\big)\le
\tfrac12\lVert z-z'\rVert_\infty^2$.
\end{lemma}
\begin{proof}
Let $A(z)=\log\sum_j e^{z_j}$, so that $\nabla A(z)=\operatorname{softmax}(z)=:p$. Writing out the
divergence gives $\mathrm{KL}(p\,\|\,p')=A(z')-A(z)-\langle\nabla A(z),z'-z\rangle$. With $v=z'-z$, Taylor's
theorem gives $\mathrm{KL}(p\,\|\,p')=\int_0^1(1-u)\,v^\top\nabla^2A(z+uv)\,v\,du$. The Hessian at a point
$\xi$ is $\operatorname{diag}(p_\xi)-p_\xi p_\xi^\top$, so $v^\top\nabla^2A(\xi)v$ is the variance of $v_j$
under $j\sim p_\xi$. A variable with values in $[\min_jv_j,\max_jv_j]$ has variance at most
$(\max_jv_j-\min_jv_j)^2/4\le\lVert v\rVert_\infty^2$. Integrating gives the claim.
\end{proof}

\begin{proof}[Proof of Proposition~\ref{prop:trunc}]
By the triangle inequality and $\delta_s\le\rho^{s-1}\delta_1$,
$\lVert h_T-h_t\rVert\le\sum_{s=t+1}^{T}\delta_s\le\delta_1\sum_{s=t+1}^{T}\rho^{s-1}
=\delta_1\rho^{t}(1-\rho^{T-t})/(1-\rho)\le\delta_1\rho^t/(1-\rho)$. The readout condition gives
$\lVert z_T-z_t\rVert_\infty\le L\,\delta_1\rho^t/(1-\rho)$, and Lemma~\ref{lem:kl} gives the bound on the
divergence. If $F$ is a $\rho$-contraction then $\delta_{s+1}=\lVert F(h_s)-F(h_{s-1})\rVert\le\rho\,\delta_s$.
\end{proof}

\begin{proposition}[Linear recurrence]
\label{prop:linear}
Let $h_s=Jh_{s-1}+Be$ with $J=V\Lambda V^{-1}$ diagonalisable, eigenvalues
$1>|\lambda_1|\ge\dots\ge|\lambda_D|$, $\kappa=\lVert V\rVert\,\lVert V^{-1}\rVert$ and
$h^\star=(I-J)^{-1}Be$. Fix $t<T$, put $m=T-t+1$, and for $0\le k\le D$ let
\begin{equation*}
\Delta J_k=V\operatorname{diag}\big(\lambda_i^{m}-\lambda_i\big)_{i\le k}V^{-1},\qquad
\Delta B_k=V\operatorname{diag}\Big(\frac{\lambda_i-\lambda_i^{m}}{1-\lambda_i}\Big)_{i\le k}V^{-1}B,
\end{equation*}
where the diagonal entries with $i>k$ are zero. Both have rank at most $k$. The student that applies
$(J,B)$ in its first $t-1$ blocks and $(J+\Delta J_k,\,B+\Delta B_k)$ in its last block ends in a state
$\hat h_t$ with
\begin{equation*}
\lVert h_T-\hat h_t\rVert\le\kappa\,|\lambda_{k+1}|^{t}\big(1+|\lambda_{k+1}|^{T-t}\big)\lVert
h^\star-h_0\rVert\le 2\kappa\,|\lambda_{k+1}|^{t}\,\lVert h^\star-h_0\rVert
\end{equation*}
for every $e$ and $h_0$, with $\lambda_{D+1}=0$. For $k=0$ the student is the teacher at $t$ loops.
\end{proposition}
\begin{proof}
In the coordinates $c=V^{-1}h$ and $b=V^{-1}Be$ the recurrence is $c_{s,i}=\lambda_ic_{s-1,i}+b_i$ with fixed
point $c^\star_i=b_i/(1-\lambda_i)$, so $c_{s,i}-c^\star_i=\lambda_i^{s}(c_{0,i}-c^\star_i)$, and $m$ steps
map $c_i$ to $\lambda_i^{m}c_i+b_i(1-\lambda_i^{m})/(1-\lambda_i)$. For $i\le k$ the last block has
eigenvalue $\lambda_i+(\lambda_i^{m}-\lambda_i)=\lambda_i^{m}$ and input coefficient
$b_i+b_i(\lambda_i-\lambda_i^{m})/(1-\lambda_i)=b_i(1-\lambda_i^{m})/(1-\lambda_i)$, which is the $m$-step
map. The student therefore reaches $c_{t-1+m,i}=c_{T,i}$ in these coordinates. For $i>k$ the student is at
$c_{t,i}$, and $c_{T,i}-c_{t,i}=(\lambda_i^{T}-\lambda_i^{t})(c_{0,i}-c^\star_i)$. Hence
$h_T-\hat h_t=V\,\mathcal D\,V^{-1}(h_0-h^\star)$ with $\mathcal D$ diagonal, zero for $i\le k$ and of
modulus at most $|\lambda_i|^{t}(1+|\lambda_i|^{T-t})\le|\lambda_{k+1}|^{t}(1+|\lambda_{k+1}|^{T-t})$ for
$i>k$.
\end{proof}
If $J$ is real and $k$ does not split a pair of conjugate eigenvalues, $\Delta J_k$ and $\Delta B_k$ are
real. In the same model a change shared by all $t$ steps does equally well: replacing $\lambda_i$ by a
$t$-th root of $\lambda_i^{T}$ for $i\le k$, and rescaling the matching input coefficients so that the fixed
point is unchanged, also reproduces the first $k$ modes of $h_T$ exactly. This agrees with the
shared-adapter control at 4 and 8 steps in Section~\ref{sec:huginn} and does not explain its shortfall at
12.

\section{Per-loop refinement in the teachers}
\label{app:refinement}
\begin{figure}[h]\centering
\includegraphics[width=0.85\linewidth]{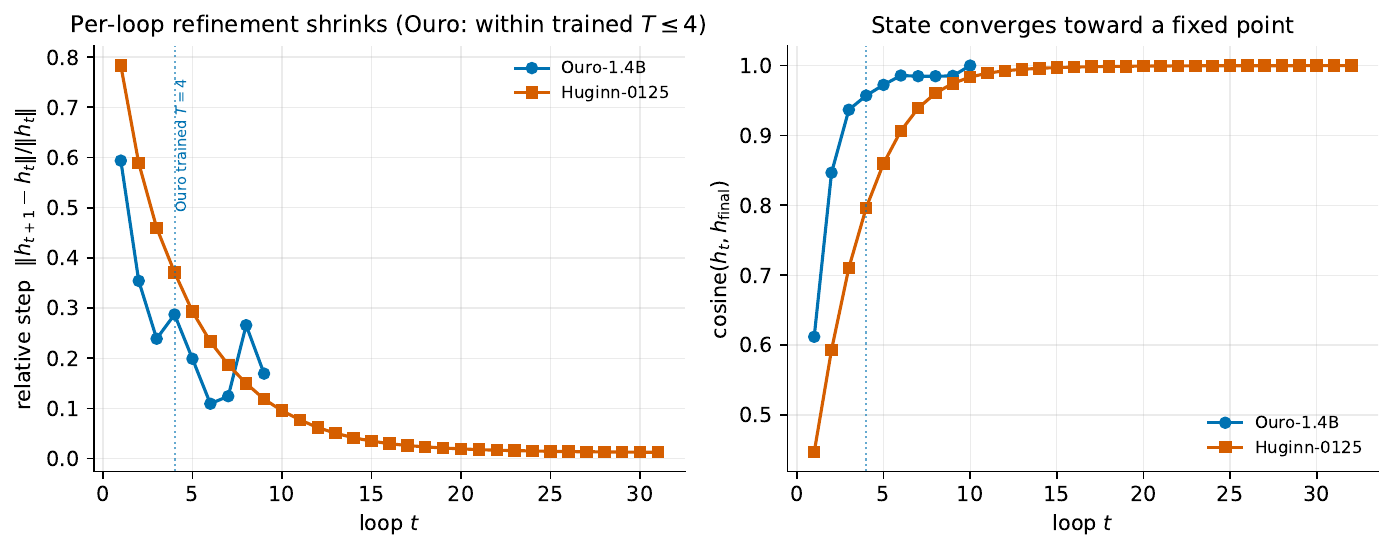}
\caption{Relative change of the hidden state per loop (left) and cosine similarity to the final state
(right) for Ouro-1.4B and Huginn-3.5B.}
\label{fig:refinement}
\end{figure}

Fig.~\ref{fig:refinement} shows how much each loop changes the hidden state in the two teachers. The
relative change $\lVert h_{s+1}-h_s\rVert/\lVert h_s\rVert$ falls with the loop index within the range each
model was trained for, and the state is close to its final value (cosine similarity above $0.98$) after
about five loops for Ouro and ten for Huginn. This is the saturation visible in the teachers' accuracy, which grows quickly over the
first loops and little afterwards.

\section{Public feed-forward models of similar size}
\label{app:dense}
The students are compared with their looped teacher throughout. Since a student is an ordinary feed-forward
transformer, Table~\ref{tab:dense} also places the three Ouro students next to eight public feed-forward
models between 1.5B and 3.8B parameters, scored with the same harness, prompts, shot counts and example
limits. The models and the Hugging Face repositories they were taken from are listed in
Table~\ref{tab:dense-models}. These models differ from the students and from one another in
training data, and none of them was aligned to the multiple-choice format, so the table gives reference
points and is not a controlled comparison.

On the mean of the eight tasks that every model completed, the 24-layer student ($0.578$) is above the three
models between 1.5B and 1.7B parameters ($0.529$ to $0.563$). The 48-layer student ($0.652$) is level with
Phi-2 ($0.651$) and above Granite-3.3-2B and SmolLM3-3B. The 72-layer student ($0.679$) is level with
Phi-3-mini and Phi-4-mini on the multiple-choice tasks and $1$ to $2$ points below them on the eight-task
mean. The gap is on MMLU and GSM8K, and on BBH, where Phi-3-mini scores $0.725$ against $0.632$.

\begin{table}[h]\centering\small
\caption{Public models used as reference points.}
\label{tab:dense-models}
\begin{tabular}{lll}
\toprule
\rowcolor{hdrgray}
model & repository & reference \\
\midrule
OLMo-2-1B & \path{allenai/OLMo-2-0425-1B} & \citet{olmo2024furious} \\
Falcon3-1B & \path{tiiuae/Falcon3-1B-Base} & \\
SmolLM2-1.7B & \path{HuggingFaceTB/SmolLM2-1.7B} & \citet{allal2025smollm2} \\
Granite-3.3-2B & \path{ibm-granite/granite-3.3-2b-instruct} & \\
Phi-2 & \path{microsoft/phi-2} & \\
SmolLM3-3B & \path{HuggingFaceTB/SmolLM3-3B} & \\
Phi-3-mini & \path{microsoft/Phi-3-mini-4k-instruct} & \citet{abdin2024phi3} \\
Phi-4-mini & \path{microsoft/Phi-4-mini-instruct} & \citet{abouelenin2025phi4mini} \\
\bottomrule
\end{tabular}
\end{table}

\begin{table}[h]\centering\small
\caption{\textbf{Ouro students and public feed-forward models}, ordered by parameter count. MC is the mean
of the six zero-shot multiple-choice tasks, and \emph{mean-8} is the mean of those six, MMLU and GSM8K.
BBH and MMLU-Pro were not run for every model, and \emph{mean-10} is given where both were.}
\label{tab:dense}
\begin{tabular}{lcccccccc}
\toprule
\rowcolor{hdrgray}
model & params & MC & MMLU & GSM8K & mean-8 & BBH & MMLU-Pro & mean-10 \\
\midrule
\rowcolor{ourhl} student, 24 layers & 1.4B & 0.607 & 0.506 & 0.474 & 0.578 & 0.325 & 0.222 & 0.517 \\
OLMo-2-1B & 1.5B & 0.587 & 0.444 & 0.342 & 0.538 & 0.296 & 0.137 & 0.474 \\
Falcon3-1B & 1.7B & 0.567 & 0.476 & 0.354 & 0.529 & 0.326 & 0.178 & 0.474 \\
SmolLM2-1.7B & 1.7B & 0.616 & 0.524 & 0.286 & 0.563 & 0.358 & 0.198 & 0.506 \\
Granite-3.3-2B & 2.5B & 0.617 & 0.558 & 0.676 & 0.617 &  &  &  \\
\rowcolor{ourhl} student, 48 layers & 2.7B & 0.647 & 0.624 & 0.712 & 0.652 & 0.523 & 0.362 & 0.610 \\
Phi-2 & 2.8B & 0.674 & 0.586 & 0.578 & 0.651 & 0.593 & 0.273 & 0.607 \\
SmolLM3-3B & 3.1B & 0.642 & 0.632 & 0.326 & 0.601 &  &  &  \\
Phi-3-mini & 3.8B & 0.673 & 0.714 & 0.830 & 0.698 & 0.725 &  &  \\
Phi-4-mini & 3.8B & 0.663 & 0.697 & 0.832 & 0.688 &  &  &  \\
\rowcolor{ourhl} student, 72 layers & 4.0B & 0.669 & 0.683 & 0.730 & 0.679 & 0.632 & 0.431 & 0.649 \\
\bottomrule
\end{tabular}
\end{table}

\end{document}